\documentclass[lettersize,journal]{IEEEtran}

\usepackage{amsmath,amsfonts}
\usepackage{algorithmic}
\usepackage{algorithm}
\usepackage{array}
\usepackage[caption=false,font=normalsize,labelfont=sf,textfont=sf]{subfig}
\usepackage{stfloats}
\usepackage{url}
\usepackage{verbatim}
\usepackage{graphicx}
\usepackage{cite}
\usepackage{amssymb}
\usepackage{booktabs}
\usepackage{multirow}
\usepackage{textcomp}
\usepackage{bm}
\usepackage{soul}
\usepackage{makecell}
\usepackage{arydshln}
\usepackage[switch]{lineno}
\usepackage[T1]{fontenc}
\usepackage{color}
\usepackage{xparse}
\usepackage{xkeyval}
\usepackage{tcolorbox}
\usepackage{wrapfig}
\usepackage{adjustbox}
\usepackage{color, colortbl}
\usepackage{xcolor}
\usepackage{tabularx}
\usepackage{array}
\usepackage{cancel}
\usepackage{setspace}

\definecolor{LightGray}{gray}{0.88}

\usepackage[colorlinks,linkcolor=black,filecolor=black,urlcolor=black,citecolor=black]{hyperref}

\makeatletter
\newif\ifAuthorbibHasWraplines
\define@key{authorbib}{scale}[1]{%
\def\AuthorbibKVMacroScale{#1}%
}
\define@key{authorbib}{wraplines}{%
\AuthorbibHasWraplinestrue
\def\AuthorbibKVMacroWraplines{#1}%
}
\define@key{authorbib}{imagewidth}[4cm]{%
\def\AuthorbibKVMacroImagewidth{#1}%
}
\define@key{authorbib}{overhang}[10pt]{%
\def\AuthorbibKVMacroOverhang{#1}%
}
\define@key{authorbib}{imagepos}[l]{%
\def\AuthorbibKVMacroImagepos{#1}%
}
\makeatother

\presetkeys{authorbib}{imagepos=l, imagewidth=4cm, overhang=20pt}{}
\newlength{\AuthorbibTopSkip}
\newlength{\AuthorbibBottomSkip}
\NewDocumentCommand{\authorbibliography}{+o+m+m}{%
    \begingroup
    \AuthorbibHasWraplinesfalse
    \def\AuthorbibKVMacroWraplines{}%
    \IfNoValueTF{#1}{}{\setkeys{authorbib}{#1}}%
    \vspace{\AuthorbibTopSkip}
    \noindent\relax
    \makeatletter
    \ifAuthorbibHasWraplines
        \begin{wrapfigure}[\AuthorbibKVMacroWraplines]{\AuthorbibKVMacroImagepos}[\AuthorbibKVMacroOverhang]{\AuthorbibKVMacroImagewidth}
            \includegraphics[scale=\AuthorbibKVMacroScale]{#2}
        \end{wrapfigure}
    \else
        \begin{wrapfigure}{\AuthorbibKVMacroImagepos}[\AuthorbibKVMacroOverhang]{\AuthorbibKVMacroImagewidth}
            \includegraphics[scale=\AuthorbibKVMacroScale]{#2}
        \end{wrapfigure}
    \fi
    \makeatother
    #3
    \vspace{\AuthorbibBottomSkip}
    \par
    \endgroup
}

\begin{document}

\title{Adaptive Memory-Augmented Large Multimodal Model \\ for Unified Video Segmentation and Understanding}

\author{Jingfeng~Gou,
        Zhengyuan~Cao,
        Chengrui Lu,
        Jisheng~Dang,
        Bimei~Wang,
        Hong~Peng,
        Jingwen~Zhao,
        Bin~Hu, ~\IEEEmembership{Fellow, ~IEEE},
        Qi Tian, ~\IEEEmembership{Fellow, ~IEEE,
        and~Tat-Seng~Chua}%
\thanks{This work was supported in part by National Natural Science Foundation of China(Grant No.U24B20186), and supported by the WQ \& UCAS Research Academy Intelligent Computing Center (WRA-ICC) and the Super-computing Center of Lanzhou University. (Corresponding authors: Hong Peng, Bin Hu and Jisheng Dang.)}%

\thanks{Jingfeng Gou, Zhengyuan~Cao, Chengrui Lu,Jisheng Dang,  Bimei Wang, Hong Peng, Jingwen Zhao and Bin Hu are with the School of Information Science and Engineering, Lanzhou University, Lanzhou 730000, China. (E-mail: goujf2024@lzu.edu.cn; czhengyuan2025@lzu.edu.cn;luchr2024@lzu.edu.cn; dangjisheng@lzu.edu.cn; wangbimei@lzu.edu.cn; pengh@lzu.edu.cn; bh@lzu.edu.cn).}%

\thanks{Qi Tian is with Cloud and AI BU, Huawei, Shenzhen, Guangdong 518129,
China (e-mail: tian.qi1@huawei.com).}

\thanks{Tat-Seng Chua is with the National University of Singapore, Singapore 119077 (E-mail: dcscts@nus.edu.sg).}

 \thanks{*Corresponding author: Jisheng Dang, Bin Hu and Hong Peng.}

}

\maketitle

\begin{abstract}

Multimodal large language models have demonstrated strong open-ended reasoning ability in image and short-video understanding. However, for video segmentation and understanding, existing methods still rely mainly on current observations or implicit temporal propagation inside the backbone, and thus struggle to explicitly and efficiently exploit task-relevant historical visual evidence. This issue becomes more pronounced in challenging scenarios involving appearance variation, occlusion, fast motion, and distractor instances. To address this problem, we propose an adaptive memory-augmented large multimodal model for video segmentation and understanding. Our method organizes past observations into an object-centric memory bank and introduces a task-conditioned sparse retrieval mechanism that selectively recalls the most relevant object-level historical features according to the current instruction and segmentation intent, avoiding expensive dense attention over all historical context. On top of this, we design an adaptive gated fusion module to dynamically regulate the contribution of retrieved history, thereby suppressing irrelevant context and reducing noise accumulation during fusion. To improve performance while preserving the robustness of the original framework,We further generalize query-conditioned temporal evidence utilization across tasks, realizing it through object-centric memory retrieval for segmentation and adaptive visual resource allocation for video understanding. 
The proposed memory module is plug-and-play and can be readily integrated into unified multimodal video understanding frameworks. Extensive experiments show that our method consistently improves strong baselines across multiple video segmentation and understanding tasks, with particularly notable gains in complex scenes with occlusion, appearance changes, and heavy distractors. Our code is available at \url{https://github.com/18180000/AMaSa2VA}.
\end{abstract}


\section{Introduction}

\begin{figure*}[!t]
\centering
\captionsetup{justification=centering,singlelinecheck=true}
\includegraphics[width=7in]{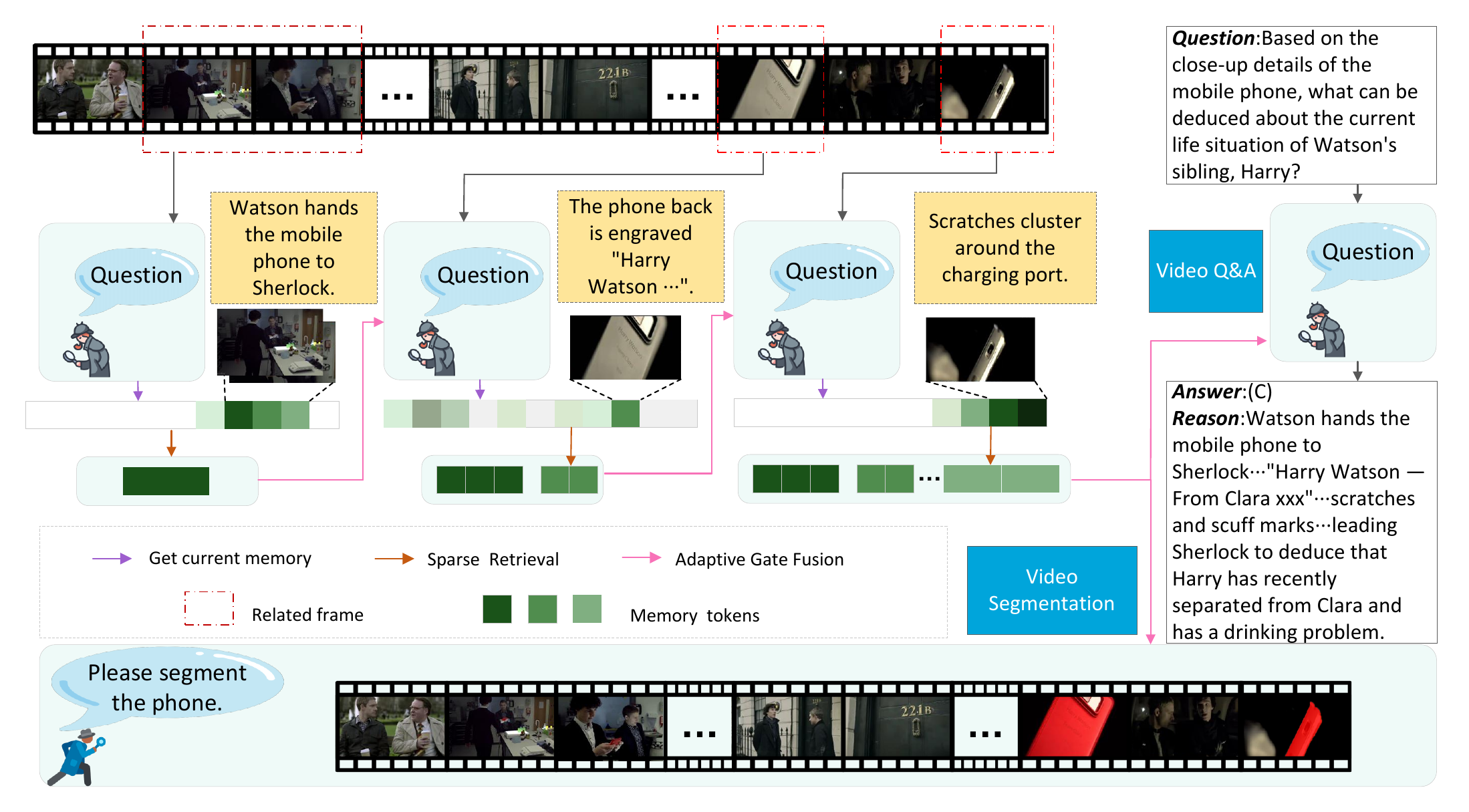}
\caption{{\bfseries Video Segmentation and Semantic Understanding with Historical Visual Evidence:} The key information related to a target object often cannot be fully determined from the current visual observation alone, and must be complemented with historical visual evidence. The model should not only precisely segment the current target, but also retrieve and integrate target-relevant historical cues to enable reliable semantic understanding and reasoning.}
\label{fig_motivation}
\end{figure*}

\IEEEPARstart{L}{\lowercase{arge}} multimodal large language models (MLLMs) have evolved rapidly from general vision--language pre-training into instruction-following systems that support open-ended multimodal reasoning \cite{yin2024mllm_survey,li2022blip,li2023blip2,liu2023visual_instruction_tuning,liu2024llava15}. At the same time, recent video MLLMs have extended these capabilities from static images to dynamic visual streams, supporting video-grounded conversation, video question answering, and long-video understanding through improved tokenization, temporal modeling, and multimodal alignment \cite{zhang2023videollama,lin2024videollava,li2024llamavid,liu2024stllm,maaz2024videochatgpt}. In parallel, promptable segmentation models such as Segment Anything and SAM-2 have substantially advanced open-world visual perception by making high-quality image and video segmentation more accessible \cite{kirillov2023segment,ravi2025sam2}. Taken together, these developments have made unified dense grounded video understanding an increasingly relevant research direction, where high-level semantic reasoning and pixel-level spatiotemporal perception are addressed within a single framework.

A key problem in this direction is \emph{language-guided video segmentation and understanding}. Given a video and a natural-language instruction, the model is expected not only to interpret the scene and answer semantically rich queries, but also to localize, segment, and track the referred target over time. This capability is important for applications such as interactive video editing, embodied perception, robotics, surveillance, and assistive visual systems \cite{dang2026sstp,oh2019stm,dang2026vdn,botach2022mttr,wu2022referformer,ding2023mevis,ravi2025sam2}. Despite recent progress, existing systems still fall short of fully meeting this goal.

A major challenge lies in the gap between \emph{reasoning} and \emph{grounding}. Recent video MLLMs exhibit strong semantic understanding, but they usually operate on frame- or clip-level tokens and therefore provide only coarse spatial grounding \cite{zhang2023videollama,lin2024videollava,li2024llamavid,liu2024stllm,maaz2024videochatgpt}. In contrast, video perception models, including memory-based video object segmentation and promptable tracking systems, offer precise spatial localization but are not designed for open-ended language understanding or multimodal reasoning \cite{oh2019stm,yang2021aot,yang2022deaot,cheng2022xmem,cheng2024cutie,ravi2025sam2}. Recent grounded MLLMs, including Osprey, LISA, GLaMM, PixelLM, GSVA, OMG-LLaVA, PSALM, VIP-LLaVA, GroundHog, and LLaVA-Grounding, have started to narrow this gap by extending multimodal reasoning from image-level understanding to region- and pixel-level prediction \cite{yuan2024osprey,lai2024lisa,rasheed2024glamm,ren2024pixellm,xia2024gsva,zhang2024omgllava,zhang2024psalm,cai2024vipllava,zhang2024groundhog,zhang2024llava_grounding}. In the video setting, MTTR, ReferFormer, UniRef++, OnlineRefer, VISA, and VideoLISA further demonstrate the feasibility of combining language understanding with temporal grounding \cite{botach2022mttr,wu2022referformer,wu2023unirefpp,wu2023onlinerefer,yan2024visa,bai2024videolisa}. However, even in unified systems such as Sa2VA, temporal evidence is still used largely \emph{implicitly}, either through multimodal token fusion or through propagation-based memory within the segmentation backbone \cite{yuan2025sa2va}.

This issue becomes more evident in realistic videos. The referred target may undergo large appearance changes, long-term occlusion, fast motion, camera motion, or interference from similar instances. Under such conditions, the information needed to identify and interpret the current target is often not fully contained in the current frame. Instead, it may depend on previously observed visual evidence. Prior work on memory-based video segmentation has shown that historical object representations are important for temporal association and identity preservation \cite{oh2019stm,yang2021aot,yang2022deaot,cheng2022xmem,cheng2024cutie}. Meanwhile, referring video object segmentation studies suggest that temporally distributed evidence should be selected according to the current expression or query, rather than reused indiscriminately \cite{botach2022mttr,wu2022referformer,wu2023onlinerefer,ding2023mevis,yan2024visa}. 
These observations suggest that historical context should not be reused uniformly, instead, task-relevant temporal evidence should be selectively utilized according to the current query.

In this work, we present \textbf{Adaptive Memory-Augmented Large Multimodal Model for Video Segmentation and Understanding}, a simple and effective extension of the Sa2VA paradigm \cite{yuan2025sa2va}. Our main idea is to convert past observations into a structured \emph{object-centric memory bank}, retrieve task-relevant historical entries using a query derived from the current instruction or segmentation intent, and inject the retrieved evidence into the prompt space of the segmentation decoder. Rather than storing raw frame tokens, we maintain compressed object-level representations extracted from historical masks and features, which are better suited to temporal identity preservation and are more efficient than dense frame-level memory \cite{oh2019stm,yang2021aot,yang2022deaot,cheng2022xmem,cheng2024cutie}. To avoid introducing stale or irrelevant context, we combine task-conditioned sparse retrieval with adaptive prompt fusion, allowing the model to use historical evidence when it is helpful and revert to the original prompt when it is not.We further introduce a compatibility-aware fallback routing strategy that activates the memory-augmented branch only when the retrieved historical evidence is sufficiently compatible with the current prediction, thereby preserving the robustness of the baseline model.

This design has three main advantages. First, it improves cross-frame target consistency without modifying the core MLLM or SAM-2 backbone, thereby retaining the flexibility of the original unified framework \cite{ravi2025sam2,yuan2025sa2va}. Second, by retrieving history at the object level instead of propagating dense features indiscriminately, it is naturally better suited to ambiguous scenes involving distractors, occlusion, and appearance variation \cite{cheng2022xmem,cheng2024cutie}.
Third, the proposed memory design reflects a general principle of query-conditioned temporal evidence utilization that can be extended to video understanding through adaptive visual resource allocation \cite{yuan2025sa2va}. 
In this way, the proposed method connects memory-based video segmentation with instruction-following multimodal video understanding through a shared principle of query-conditioned temporal evidence utilization.

In summary, our work makes the following contributions:
\begin{itemize}
    \item We propose an adaptive memory-augmented framework for video segmentation and understanding that extends unified SAM-2 and MLLM systems with explicit historical evidence retrieval.
    \item We introduce an object-centric memory bank with task-conditioned sparse retrieval, lightweight prompt adaptation, and adaptive gating, enabling the model to incorporate relevant historical observations into the current segmentation process.
    \item We design a compatibility-aware fallback routing strategy that suppresses unreliable memory fusion and provides a robust fallback to the baseline path with negligible inference overhead.
    \item Extensive experiments demonstrate that the proposed design improves video segmentation and multimodal understanding in challenging scenarios involving occlusion, appearance variation, and distractor-heavy scenes.
\end{itemize}

\section{Related Work}

\subsection{Large Multimodal Models for Image and Video Understanding}

Recent MLLMs have shifted multimodal learning from task-specific vision--language pipelines to unified instruction-following systems. A recent survey in \emph{National Science Review} identifies architecture design, multimodal alignment, training data, and evaluation as the main axes of this development \cite{yin2024mllm_survey}. Early representative works such as BLIP and BLIP-2 establish effective paradigms for connecting visual encoders with language models through bootstrapped supervision and lightweight querying modules \cite{li2022blip,li2023blip2}. LLaVA and its stronger variants further show that visual instruction tuning can substantially improve multimodal dialogue and reasoning \cite{liu2023visual_instruction_tuning,liu2024llava15}. Extending this line to videos, Video-LLaMA, Video-LLaVA, LLaMA-VID, ST-LLM, and Video-ChatGPT enhance temporal tokenization, unified representation learning, and temporal reasoning for video-language understanding \cite{zhang2023videollama,lin2024videollava,li2024llamavid,liu2024stllm,maaz2024videochatgpt,dang2026synpo}.
These models have significantly improved semantic video understanding. However, most of them still reason over sparse frame- or clip-level tokens and therefore provide only coarse grounding. As a result, they are not sufficient for tasks that require simultaneous semantic understanding and pixel-level spatiotemporal localization. Our work targets this missing capability by integrating explicit historical evidence retrieval into a unified dense grounded video framework.

\subsection{Grounded Multimodal Models for Dense Visual Understanding}

To bridge high-level reasoning and fine-grained perception, a growing body of work augments MLLMs with region- or pixel-level grounding. Osprey introduces mask-aware visual instruction tuning for pixel-level understanding \cite{yuan2024osprey}. LISA connects a special segmentation token to a segmentation decoder, enabling reasoning-driven mask prediction \cite{lai2024lisa}. GLaMM, PixelLM, GSVA, OMG-LLaVA, and PSALM further push grounded conversation and segmentation toward more unified dense prediction settings \cite{rasheed2024glamm,ren2024pixellm,xia2024gsva,zhang2024omgllava,zhang2024psalm}. Other efforts, including VIP-LLaVA, GroundHog, and LLaVA-Grounding, explore arbitrary visual prompts, holistic segmentation grounding, and grounded visual chat \cite{cai2024vipllava,zhang2024groundhog,zhang2024llava_grounding}. In parallel, Segment Anything and SAM-2 provide strong promptable segmentation backbones for both images and videos \cite{kirillov2023segment,ravi2025sam2}.

Although these grounded MLLMs substantially improve dense visual understanding, most are still centered on images, and even their video extensions typically rely on implicit temporal modeling rather than explicit retrieval of task-relevant historical evidence. By contrast, our method explicitly treats historical context as retrievable evidence and uses it to improve current-frame segmentation and understanding under ambiguous temporal dynamics.

\subsection{Historical Context Modeling for Video Segmentation and Understanding}
Historical context modeling is central to video segmentation because predictions in the current frame often depend on previously observed appearance, motion, and identity cues. Recent surveys emphasize that memory design, temporal consistency, and long-range association remain key challenges in video segmentation and related tasks \cite{zhou2023video_segmentation_survey,dang2024stcm,dang2024tspsm}. In video object segmentation, STM pioneers explicit space-time memory reading from historical frames \cite{oh2019stm}. AOT and DeAOT strengthen object-level association and hierarchical propagation \cite{yang2021aot,yang2022deaot}; XMem revisits long-term memory management through a multi-store design \cite{cheng2022xmem}; and Cutie further emphasizes top-down object-centric memory reading under distractors and appearance changes \cite{cheng2024cutie}. Related efforts such as UniVS, Tube-Link, DVIS, and DVIS++ move toward broader promptable and universal video segmentation settings \cite{li2024univs,li2023tubelink,zhang2023dvis,zhang2025dvispp}.

Historical evidence is also important for language-guided video segmentation. MTTR and ReferFormer formulate referring video object segmentation with multimodal transformers \cite{botach2022mttr,wu2022referformer}, while UniRef++ and OnlineRefer further improve spatial-temporal grounding and online association \cite{wu2023unirefpp,wu2023onlinerefer}. MeViS emphasizes motion-centric expressions and temporally distributed evidence \cite{ding2023mevis}, and VISA and VideoLISA extend this direction toward reasoning-driven video segmentation with large language models \cite{yan2024visa,bai2024videolisa}. 
More recently, Sa2VA couples SAM-2 and MLLMs for unified dense grounded understanding \cite{yuan2025sa2va}, while RGA3 further explores object-centric video reasoning through visual grounding and referring \cite{wang2025rga3}.

Existing memory-based VOS methods primarily design memory reading for temporal propagation, object association, or long-term memory management within the segmentation pipeline~\cite{oh2019stm,yang2021aot,yang2022deaot,cheng2022xmem,cheng2024cutie}. In contrast, our goal is not to introduce another generic VOS memory architecture, but to augment the instruction-guided prompt pathway of Sa2VA~\cite{yuan2025sa2va} with explicit historical object evidence. AMaSa2VA selectively retrieves historical observations associated with the current referred target, injects them into the Sa2VA segmentation prompt, and preserves the original prediction through compatibility-aware fallback when memory augmentation is unreliable. Thus, our contribution lies in integrating explicit historical evidence retrieval with instruction-guided multimodal segmentation rather than in object-centric memory itself.

\section{Methodology}
\begin{figure*}[!t]
\centering
\includegraphics[width=7in]{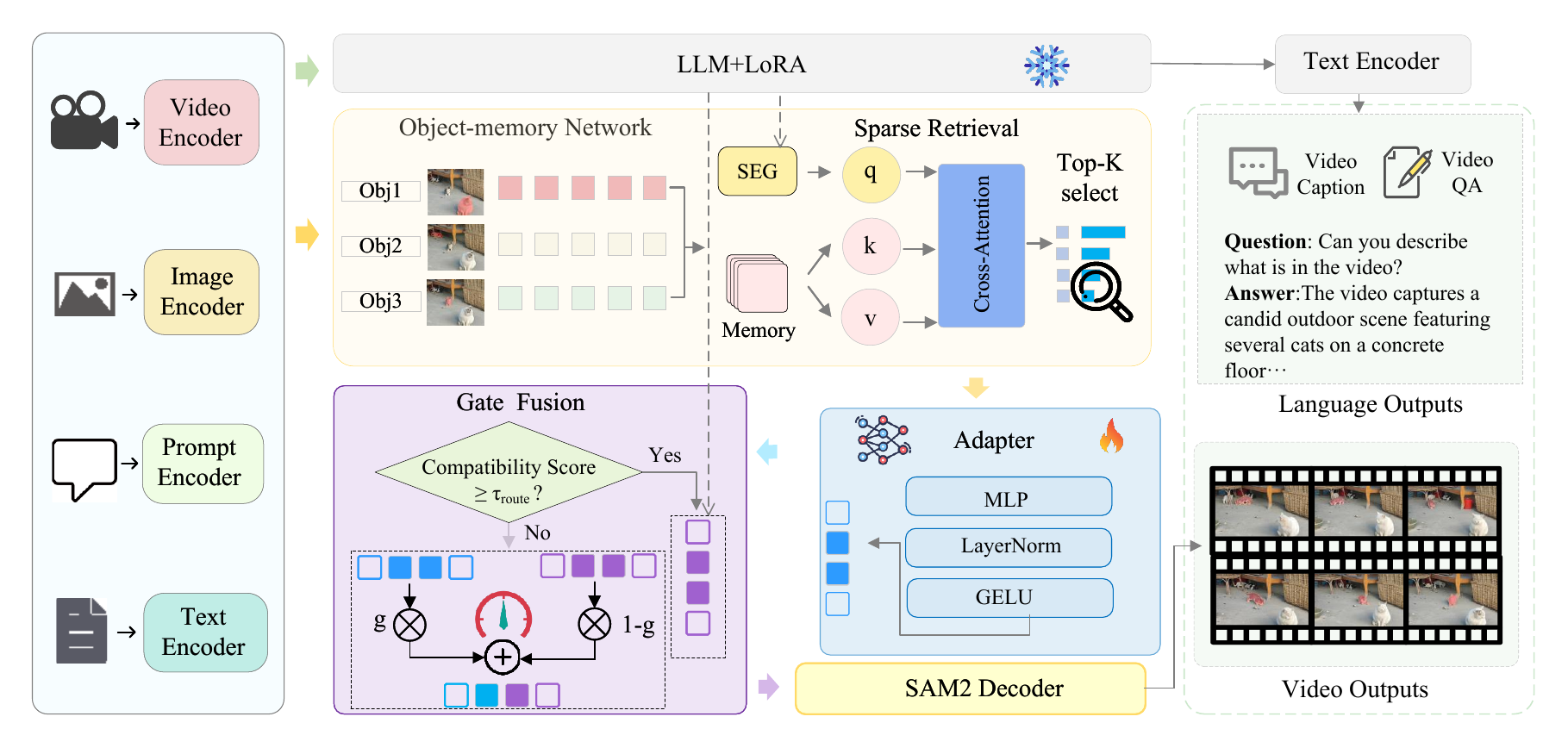}%
\label{fig_first_case}
\caption{Overview of the proposed adaptive memory-augmented framework. Historical object observations are first organized into an object-centric memory bank. For each current frame, the model performs task-conditioned sparse retrieval to recall the most relevant historical evidence, maps the retrieved context into the prompt space through a lightweight adapter, and adaptively fuses it with the original segmentation prompt. A compatibility-aware fallback routing strategy further preserves the baseline path when the retrieved historical evidence is unreliable.}
\label{fig_sim}
\end{figure*}
\subsection{Overview}
Sa2VA provides a unified framework for dense grounded understanding in images and videos by coupling a multimodal large language model with a promptable segmentation model \cite{yuan2025sa2va,ravi2025sam2}. Given a video and a text instruction, sparsely sampled visual tokens and the input query are projected into a shared multimodal token space to produce instruction-aware representations. The hidden state of the generated segmentation token is then used as the prompt for the segmentation decoder, following the embedding-driven mask prediction paradigm of recent grounded MLLMs \cite{yuan2025sa2va,lai2024lisa,dang2026desa2va}. This design connects multimodal reasoning with pixel-level spatiotemporal mask prediction within a single framework. However, Sa2VA mainly relies on the current prompt and the propagation mechanism of the segmentation backbone for temporal modeling, without explicitly organizing or retrieving historical visual evidence. This limitation becomes evident in challenging scenarios such as appearance variation, long-term occlusion, fast motion, and distractor interference, where the current frame alone may not provide sufficient evidence for robust target identification and segmentation. Prior memory-based video segmentation methods have shown that historical object representations are crucial for temporal association and identity preservation under such conditions \cite{oh2019stm,yang2021aot,yang2022deaot,cheng2022xmem,cheng2024cutie,dang2023imsfr}.

To address this limitation, we extend Sa2VA with an adaptive memory augmentation mechanism. Specifically, we introduce an object-centric memory bank to store compact historical object representations, a task-conditioned sparse retrieval module to recall relevant historical evidence, and an adaptive prompt fusion module to inject the retrieved context into the segmentation prompt.We further employ a compatibility-aware fallback routing strategy to activate the memory-augmented branch only when the retrieved evidence is sufficiently compatible, while preserving the original path as a reliable fallback.In this way, the proposed design enables explicit historical evidence retrieval for more robust video segmentation. For video question answering, which does not invoke the SAM2 segmentation branch, we instead extend the underlying principle of query-conditioned non-uniform resource allocation to frame-level visual representations.
\subsection{Adaptive Temporal Evidence Utilization}
\subsubsection{Object-Centric Memory Bank and Sparse Retrieval}

\paragraph{Object-centric Memory Construction.}
Prior work in memory-based video object segmentation has shown that mask-conditioned target representations are useful for robust temporal association \cite{oh2019stm,cheng2022xmem,dang2025asm}. Motivated by this line of work, we maintain compact target-centric historical representations rather than storing raw frame-wise tokens. For each referring expression, we extract a compact representation of the referred target region at each valid historical frame.Specifically, we extract the final FPN feature map of SAM2, denoted by $\mathbf{F}_t \in \mathbb{R}^{256\times H\times W}$, and summarize the region specified by the predicted mask $M_t^i$ using mask-guided pooling as follows:
\begin{equation}
\mathbf{v}_t^i
=
\frac{1}{|M_t^i|}
\sum_{(h,w)\in M_t^i}
\mathbf{F}_t(:,h,w).
\label{eq:mask_pool}
\end{equation}
If $M_t^i$ is empty or no valid mask is produced, the corresponding object observation is regarded as invalid and is excluded from memory construction.
Here, $\mathbf{v}_t^i \in \mathbb{R}^{256}$ denotes the compressed representation of the target region associated with referring expression $i$ at frame $t$.This operation compresses spatial features from $O(HW)$ to $O(1)$ while retaining the dominant semantics of the target region. Similar object-aware representations have proven effective for temporal association and multi-object reasoning in VOS \cite{yang2021aot,yang2022deaot}. 
To ensure causal inference, retrieval at frame $t$ uses only valid memory entries accumulated from preceding frames, and the current representation is written into the memory bank only after the current prediction is obtained. Memory and SAM2 inference states are maintained independently for each referring expression and are reinitialized before processing a new expression. For expressions referring to multiple instances, the joint target mask is treated as a single referred target.

\paragraph{Memory Compression}
A practical challenge is that the memory size grows linearly with the video length. Existing methods address this issue either by introducing dedicated long-term memory stores \cite{cheng2022xmem} or by dynamically filtering unreliable memories \cite{dang2025asm}. In our implementation, we adopt a simple yet effective compression strategy that bounds the memory capacity for each referring expression by $M_{\max}=8$. Once the memory length exceeds this budget, we merge the most similar adjacent entries:
\begin{equation}
j^\ast
=
\arg\max_j
\operatorname{sim}\!\left(\mathbf{v}_j^i,\mathbf{v}_{j+1}^i\right),
\label{eq:merge_index}
\end{equation}

\begin{equation}
\mathbf{v}_{\mathrm{merged}}
=
\frac{\mathbf{v}_{j^\ast}^i+\mathbf{v}_{j^\ast+1}^i}{2}.
\label{eq:merge_rule}
\end{equation}
Compared with a standard FIFO policy, this strategy better preserves semantically redundant yet temporally informative patterns under a fixed memory budget.
\begin{figure}[!t]
\centering
\includegraphics[width=3in]{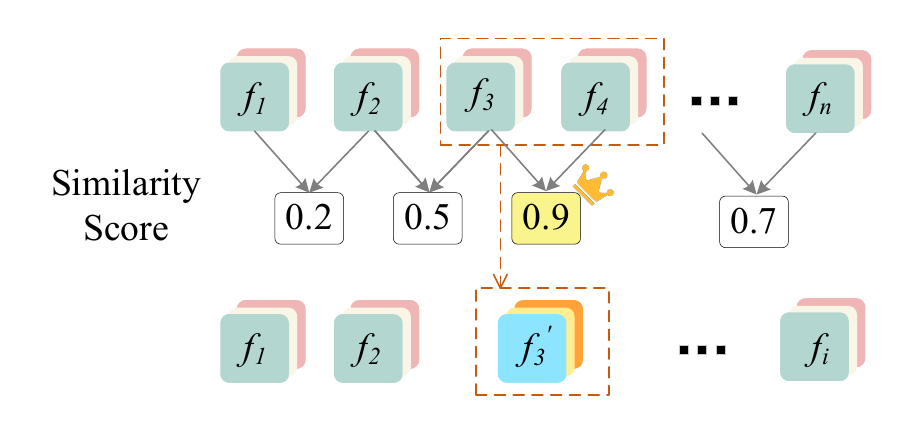}
\caption{Overview of the memory compression scheme for preserving a fixed-capacity memory pool.}
\label{fig_c}
\end{figure}

\paragraph{Task-conditioned Sparse Retrieval}

Language-guided video segmentation methods have shown that task-conditioned queries are effective for selecting target-relevant visual evidence \cite{botach2022mttr,wu2022referformer}. For each frame $t$, we construct a task-conditioned query vector $\mathbf{q}_t \in \mathbb{R}^{256}$ from the original segmentation prompt produced by the base Sa2VA pipeline. Specifically, $\mathbf{q}_t$ is obtained by projecting the hidden representation associated with the $[\mathrm{SEG}]$ token through the original Sa2VA projection layer:
\begin{equation}
\mathbf{q}_t
=
\phi_{\mathrm{seg}}
\left(
\mathbf{h}_t^{[\mathrm{SEG}]}
\right),
\label{eq:retrieval_query}
\end{equation}
where $\mathbf{h}_t^{[\mathrm{SEG}]}$ denotes the hidden state associated with the $[\mathrm{SEG}]$ token, and $\phi_{\mathrm{seg}}(\cdot)$ denotes the original Sa2VA projection. The resulting representation encodes the current referring instruction and is directly used as the task-conditioned query for historical memory retrieval. Since the projected query and the stored memory keys are both 256-dimensional, their similarities can be computed directly without introducing an additional retrieval-specific learnable projection layer.

Unless otherwise specified, the memory key and value share the same stored representation, i.e., 
$\mathbf{k}_i=\mathbf{v}_i$.
We compute the cosine similarity between $\mathbf{q}_t$ and all historical memory keys:
\begin{equation}
s_i
=
\frac{\mathbf{q}_t^\top \mathbf{k}_i}
{\lVert \mathbf{q}_t\rVert_2 \, \lVert \mathbf{k}_i\rVert_2 }.
\label{eq:cosine_similarity}
\end{equation}
To suppress irrelevant historical context and reduce computational cost, we retain only the top-$K$ entries and normalize their scores with a temperature-scaled softmax.
Let $\mathcal{T}_t$ denote the index set of these selected entries. Their retrieval weights are normalized using a temperature-scaled softmax:
\begin{equation}
w_i =
\frac{\exp(s_i/\tau)}
{\sum_{j\in\mathcal{T}_t}\exp(s_j/\tau)},
\qquad i\in\mathcal{T}_t,
\label{eq:retrieval_weight}
\end{equation}
where $\tau$ is the retrieval temperature. The retrieved historical evidence is then computed as
\begin{equation}
\mathbf{e}_t
=
\sum_{i\in\mathcal{T}_t}
w_i \mathbf{v}_i.
\label{eq:retrieved_evidence}
\end{equation}
This sparse retrieval scheme keeps the search space bounded while allowing the model to focus on the historical observations most relevant to the current referring instruction.

\paragraph{Adaptive Prompt Fusion}

The retrieved context $\mathbf{e}_t$ provides complementary temporal evidence, but directly injecting it into the prompt space may introduce noise when the retrieved memory is stale or only partially aligned with the current target. To address this issue, we first map the retrieved context into the prompt space through a lightweight adapter and then fuse it with the original prompt in an adaptive gated manner.
Let $\hat{\mathbf{p}}_t=\operatorname{PlAdapter}(\mathbf{e}_t,\mathbf{x}_t)$ denote the auxiliary prompt generated from the retrieved evidence, where $\mathbf{x}_t$ is the current-frame visual feature extracted from the frozen image encoder. Let $\mathbf{p}_{\mathrm{orig}}$ denote the original prompt produced by the base Sa2VA pipeline. Since the adapter maps retrieved evidence into the same prompt space as $\mathbf{p}_{\mathrm{orig}}$, the two prompts can be directly combined. We define the preliminary mixed prompt as:
\begin{equation}
\mathbf{p}_{\mathrm{mix}}=\alpha \hat{\mathbf{p}}_t + (1-\alpha)\mathbf{p}_{\mathrm{orig}}
\label{eq:pmix}
\end{equation}
where $\alpha\in[0,1]$ controls the contribution of retrieved context.

We then compute a cosine gate to measure the agreement between the adapted prompt and the original prompt:
\begin{equation}
g_{\mathrm{cos}}
=
\operatorname{clip}
\left(
\frac{
\operatorname{sim}(\hat{\mathbf{p}}_t,\mathbf{p}_{\mathrm{orig}})-c_0
}{
c_1-c_0
},
0,1
\right),
\label{eq:cos_gate}
\end{equation}
where $c_0$ and $c_1$ are fixed cosine-gating anchors that control the
transition range of the cosine gate. We use $c_0=0.80$ and $c_1=0.95$
throughout all experiments. The final prompt fed into the SAM2 decoder is:
\begin{equation}
\mathbf{p}_{\mathrm{final}}
=
g_{\mathrm{cos}}\mathbf{p}_{\mathrm{mix}}
+
(1-g_{\mathrm{cos}})\mathbf{p}_{\mathrm{orig}}.
\label{eq:final_prompt}
\end{equation}
This design yields an adaptive fallback behavior: when the retrieved context is consistent with the current task intent, the model benefits from historical evidence; otherwise, it automatically falls back to the original prompt produced by the base model.
\paragraph{Compatibility-Aware Fallback Routing}

For offline threshold calibration, we use a dedicated subset $\mathcal{C}$ drawn exclusively from the MeViS training split. For each candidate threshold, we apply the same routing rule used during inference and select a single global threshold that maximizes the mean segmentation performance over the calibration subset:

\begin{equation}
\tau_{\mathrm{route}}
=
\arg\max_{\tau \in [0,1]}
\frac{1}{|\mathcal{C}|}
\sum_{u \in \mathcal{C}}
(\mathcal{J}\&\mathcal{F})_{\mathrm{route}}(u;\tau),
\label{eq:tau_route}
\end{equation}

where $(\mathcal{J}\&\mathcal{F})_{\mathrm{route}}(u;\tau)$ denotes the segmentation performance of the routed prediction for calibration expression $u$ under threshold $\tau$. The resulting threshold is $\tau_{\mathrm{route}}=0.6167$ and is fixed for all reported evaluation splits. Ground-truth annotations are used only within this training calibration subset for threshold selection; no samples or annotations from MeViS \texttt{val\_u} or any other reported evaluation split are involved in calibration.

During inference, the model activates the memory-augmented branch only when the compatibility score is above the threshold; otherwise, it falls back to the original prompt:
\begin{equation}
p_{\mathrm{route}}=
\begin{cases}
p_{\mathrm{final}}, & g_{\mathrm{cos}} \ge \tau_{\mathrm{route}},\\
p_{\mathrm{orig}}, & g_{\mathrm{cos}} < \tau_{\mathrm{route}}.
\end{cases}
\label{eq:routing}
\end{equation}

This routing strategy serves as a conservative safeguard against unreliable memory fusion, while preserving the benefit of explicit historical evidence when retrieval is sufficiently compatible with the current target.

\subsubsection{Query-Conditioned Visual Resource Reallocation}
For video question answering, we estimate the relevance of each sampled frame to the input question using patch--question late interaction. Given frames $\{f_i\}_{i=1}^{N}$ and a question $q$, the relevance score is computed as
\begin{equation}
s_i =
\frac{1}{m}\sum_{j=1}^{m}
\max_k \mathbf{Q}_j^\top \mathbf{E}_{i,k},
\end{equation}
where $\mathbf{Q}$ and $\mathbf{E}_i$ denote the question-token and frame-patch embeddings, respectively.

The resulting relevance scores are used to prioritize visual resources across the sampled frames. For InternVL-based variants, question-relevant frame representations are assigned larger weights, whereas for Qwen2.5-VL-based variants, more visual tokens are allocated to highly relevant frames under a fixed overall visual budget. This operation is applied only to the video-QA pathway and does not access segmentation masks or the object-centric memory bank.

\subsection{Training Strategy and Objective}

For the memory-augmented path, we follow a plug-and-play training strategy.To preserve the zero-shot capability of the pretrained backbone while keeping the training cost low, we freeze the MLLM and SAM2 and optimize only the lightweight prompt adapter.
The sparse retrieval module is non-parametric, and the fallback routing strategy is calibrated offline and is not involved in gradient optimization.We train the adapter using a teacher-student distillation objective.Specifically, we extract a temporally optimized prompt feature from the offline full-sequence Sa2VA baseline as the teacher signal, denoted by $\mathbf{p}_{\mathrm{teacher}}$. The adapter predicts the adaptive prompt $\hat{\mathbf{p}}_t$, which is encouraged to match the teacher representation through a combination of cosine and mean-squared-error losses:
\begin{equation}
\mathcal{L}_{\mathrm{total}}
=
\mathcal{L}_{\mathrm{cos}}(\hat{\mathbf{p}}_t,\mathbf{p}_{\mathrm{teacher}})
+
\lambda \mathcal{L}_{\mathrm{MSE}}(\hat{\mathbf{p}}_t,\mathbf{p}_{\mathrm{teacher}}).
\label{eq:total_loss}
\end{equation}
In our implementation, $\lambda=0.1$. The cosine term aligns the semantic direction of the predicted prompt with the teacher representation, while the MSE term stabilizes its absolute scale. This formulation follows the general teacher-student distillation paradigm while remaining compatible with frozen-backbone adaptation \cite{hinton2015distilling}.

Finally, the compatibility-aware fallback routing mechanism is not involved in gradient optimization. Its global routing threshold is calibrated offline using only training data and fixed for all reported evaluation splits. The routing strategy is applied only at inference time. This decoupled design makes the adaptive branch easy to integrate into the base model while providing a deterministic safeguard against negative transfer.

The query-conditioned frame relevance estimation and visual resource reallocation require no additional training and are applied directly during video QA inference.
\section{Experiments and Analysis}
\subsection{Datasets and Evaluation Metrics}

\subsubsection{Datasets}
We evaluate our method on a diverse set of benchmarks covering both video segmentation and multimodal video reasoning. Specifically, we consider referring video object segmentation on MeViS~\cite{ding2023mevis}, ReVOS~\cite{yan2024visa}, and Ref-DAVIS17~\cite{khoreva2018refdavis}, as well as video question answering on Video-MME~\cite{fu2025videomme}. These benchmarks collectively assess the proposed method under a wide range of scenarios, ranging from fine-grained object-level localization and segmentation to complex multimodal temporal reasoning.

\subsubsection{Evaluation Metrics}
For segmentation tasks, we follow the standard protocol and report region similarity ($\mathcal{J}$), contour accuracy ($\mathcal{F}$), and their average ($\mathcal{J}\&\mathcal{F}$). For video question answering, we adopt the official evaluation metric of Video-MME~\cite{fu2025videomme}, i.e., multiple-choice accuracy.
\subsection{Implementation Details}

Our model is built upon the pretrained \textbf{Sa2VA} framework~\cite{yuan2025sa2va}. 
We freeze both the \textbf{SAM-2} backbone~\cite{ravi2025sam2} and the \textbf{MLLM}, 
and optimize only the lightweight prompt adapter. The adapter is trained using AdamW 
with an initial learning rate of $1\times10^{-3}$, a weight decay of $1\times10^{-4}$, 
and a batch size of 128 for 2,000 iterations. The random seed is set to 42. 
The offline teacher data used for adapter training are constructed exclusively from the 
MeViS training split, without involving the reported evaluation data.

Unless otherwise specified, we set the memory capacity to $M_{\max}=8$, the retrieval 
size to $K=4$, and the retrieval temperature to $\tau=0.4$. The prompt fusion coefficient 
is set to $\alpha=0.5$, with cosine-gating anchors $c_0=0.80$ and $c_1=0.95$.

The fallback routing threshold is fixed to $\tau_{\mathrm{route}}=0.6167$, calibrated 
offline using only training data and fixed for all reported evaluation splits.

\subsection{Quantitative Results}

\begin{table*}[t]
\centering
\caption{
Comparison with existing methods on video segmentation benchmarks
MeViS~\cite{ding2023mevis}, ReVOS~\cite{yan2024visa},
and Ref-DAVIS17~\cite{khoreva2018refdavis}.}
\label{tab:main_results}

\footnotesize
\renewcommand{\arraystretch}{1.08}
\setlength{\tabcolsep}{5pt}

\begin{tabularx}{\textwidth}{
l|
>{\centering\arraybackslash}X
>{\centering\arraybackslash}X|
>{\centering\arraybackslash}X
>{\centering\arraybackslash}X
}

\toprule

\multirow{2}{*}{\textbf{Method}}
& \multicolumn{2}{c|}{\textbf{MeViS}~\cite{ding2023mevis}}
& \multirow{2}{*}{\textbf{ReVOS}~\cite{yan2024visa}}
& \multirow{2}{*}{\textbf{Ref-DAVIS17}~\cite{khoreva2018refdavis}}
\\

\cmidrule(lr){2-3}

& \textbf{val}
& \textbf{val\_u}
&
&
\\

\midrule

LISA-7B~\cite{lai2024lisa}
& --
& --
& --
& 64.8
\\

TrackGPT-7B~\cite{zhu2023trackgpt}
& --
& --
& --
& 63.2
\\

PSALM~\cite{zhang2024psalm}
& --
& --
& --
& 68.8
\\

InstructSeg~\cite{wei2025instructseg}
& --
& --
& --
& 71.1
\\

VideoLISA-3.8B~\cite{bai2024videolisa}
& 44.4
& 54.5
& --
& 68.8
\\

VISA-13B~\cite{yan2024visa}
&   44.5
&   --
& 50.9
& 70.4
\\

\midrule

\textbf{Sa2VA-1B}~\cite{yuan2025sa2va}
&   41.7
& 53.2
& 47.6
& 69.2
\\

\textbf{Sa2VA-InternVL3-2B}~\cite{yuan2025sa2va}
&   41.1
& 51.2
& 56.0
& 74.5
\\

\textbf{Sa2VA-Qwen2.5-VL-3B}~\cite{yuan2025sa2va}
&   36.9
& 51.1
& 50.7
& 72.7
\\

\midrule

\rowcolor{gray!15}
\textbf{AMaSa2VA-1B (Ours)}
&   \textbf{43.0}
& \textbf{54.6}
& \textbf{54.6}
& \textbf{70.1}
\\

\rowcolor{gray!15}
\textbf{AMaSa2VA-InternVL3-2B (Ours)}
&   \textbf{41.2}
& \textbf{53.2}
& \textbf{57.6}
& \textbf{75.8}
\\

\rowcolor{gray!15}
\textbf{AMaSa2VA-Qwen2.5-VL-3B (Ours)}
&   \textbf{36.9}
& \textbf{51.6}
& \textbf{52.5}
& \textbf{73.9}
\\

\bottomrule
\end{tabularx}

\vspace{2pt}

\begin{minipage}{0.98\textwidth}
\footnotesize
  
\textit{Note:}
The Sa2VA-1B result of 41.7 on MeViS \texttt{val} is taken
from the original Sa2VA paper. All other Sa2VA results in
Table~\ref{tab:main_results} are our reproductions using the
officially released checkpoints under the same evaluation pipeline
as AMaSa2VA. 

\end{minipage}
\end{table*}
% \noindent\textbf{Comparison With Existing Methods.}
As shown in Table~\ref{tab:main_results}, the proposed method achieves
stable and competitive performance across multiple video segmentation benchmarks.
Compared with the corresponding Sa2VA baselines,
AMaSa2VA generally improves or maintains performance across different
backbone configurations and model scales.
Except for the Sa2VA-1B result on the official MeViS
\texttt{val} split taken from the original Sa2VA paper, all other Sa2VA
results reported in Table~\ref{tab:main_results} are reproduced using
the officially released checkpoints under the same evaluation pipeline
as AMaSa2VA.
Across different backbone scales, AMaSa2VA achieves consistent
improvements over the corresponding Sa2VA baselines on MeViS
\texttt{val\_u}, ReVOS, and Ref-DAVIS17. On MeViS \texttt{val\_u},
AMaSa2VA obtains gains of 1.4, 2.0, and 0.5 points for the 1B, 2B,
and 3B configurations, respectively. The improvements are more
pronounced on ReVOS, where AMaSa2VA achieves gains of 7.0, 1.6,
and 1.8 points over the corresponding Sa2VA baselines.
The larger improvements on ReVOS suggest that explicit historical
visual evidence is particularly beneficial for scenarios requiring
stronger expression understanding, target disambiguation, and
cross-temporal reasoning.
On Ref-DAVIS17, AMaSa2VA consistently improves over the corresponding
Sa2VA baselines, with AMaSa2VA-InternVL3-2B achieving 75.8
$\mathcal{J}\&\mathcal{F}$ among the compared methods.
Overall, these results demonstrate that the proposed memory augmentation
effectively enhances the original Sa2VA framework across different MLLM
backbones while preserving strong generalization capability.

Beyond video segmentation, we further evaluate the query-conditioned
visual resource reallocation (QCR) strategy on the Video-MME benchmark.
Different from the video segmentation branch, this video-QA pathway does
not rely on the object-centric memory bank or the SAM2-based segmentation
module.
As shown in Table~\ref{tab:videomme}, 
adding QCR to the corresponding Sa2VA baselines
yields overall gains of +1.6, +2.9, and +2.3 points
for the 1B, 2B, and 3B variants, respectively.
The gains are more pronounced on the Short and Medium subsets, while
improvements on Long videos remain limited, indicating that sparse frame
sampling may constrain the coverage of long-range evidence.
Overall, these results validate the effectiveness of query-conditioned
temporal evidence utilization beyond video segmentation.
\begin{table}[t]
\centering
\caption{  Evaluation of the query-conditioned visual
resource reallocation (QCR) strategy on Video-MME.}
\label{tab:videomme}

\scriptsize
\setlength{\tabcolsep}{2.2pt}
\renewcommand{\arraystretch}{1.08}

\begin{tabular}{@{}lcccc@{}}
\toprule
Method & Overall & Short & Medium & Long \\
\midrule

Sa2VA-1B~\cite{yuan2025sa2va}
& 44.0
& 51.6
& 42.3
& 38.2 \\

  \quad + QCR (Ours)
& 45.6 \textcolor{green}{(+1.6)}
& 55.0 \textcolor{green}{(+3.4)}
& 43.8 \textcolor{green}{(+1.5)}
& 38.4 \textcolor{green}{(+0.2)} \\

\midrule

Sa2VA-InternVL3-2B~\cite{yuan2025sa2va}
& 49.5
& 59.0
& 47.2
& 42.2 \\

  \quad + QCR (Ours)
& 52.4 \textcolor{green}{(+2.9)}
& 61.8 \textcolor{green}{(+2.8)}
& 51.0 \textcolor{green}{(+3.8)}
& 44.4 \textcolor{green}{(+2.2)} \\

\midrule

Sa2VA-Qwen2.5-VL-3B~\cite{yuan2025sa2va}
& 55.0
& 65.7
& 51.9
& 47.3 \\

  \quad + QCR (Ours)
& 57.3 \textcolor{green}{(+2.3)}
& 68.3 \textcolor{green}{(+2.6)}
& 55.6 \textcolor{green}{(+3.7)}
& 48.0 \textcolor{green}{(+0.7)} \\

\bottomrule
\end{tabular}

\end{table}
\subsection{Qualitative Results}
\begin{figure*}[!t]
\centering
\includegraphics[width=\textwidth]{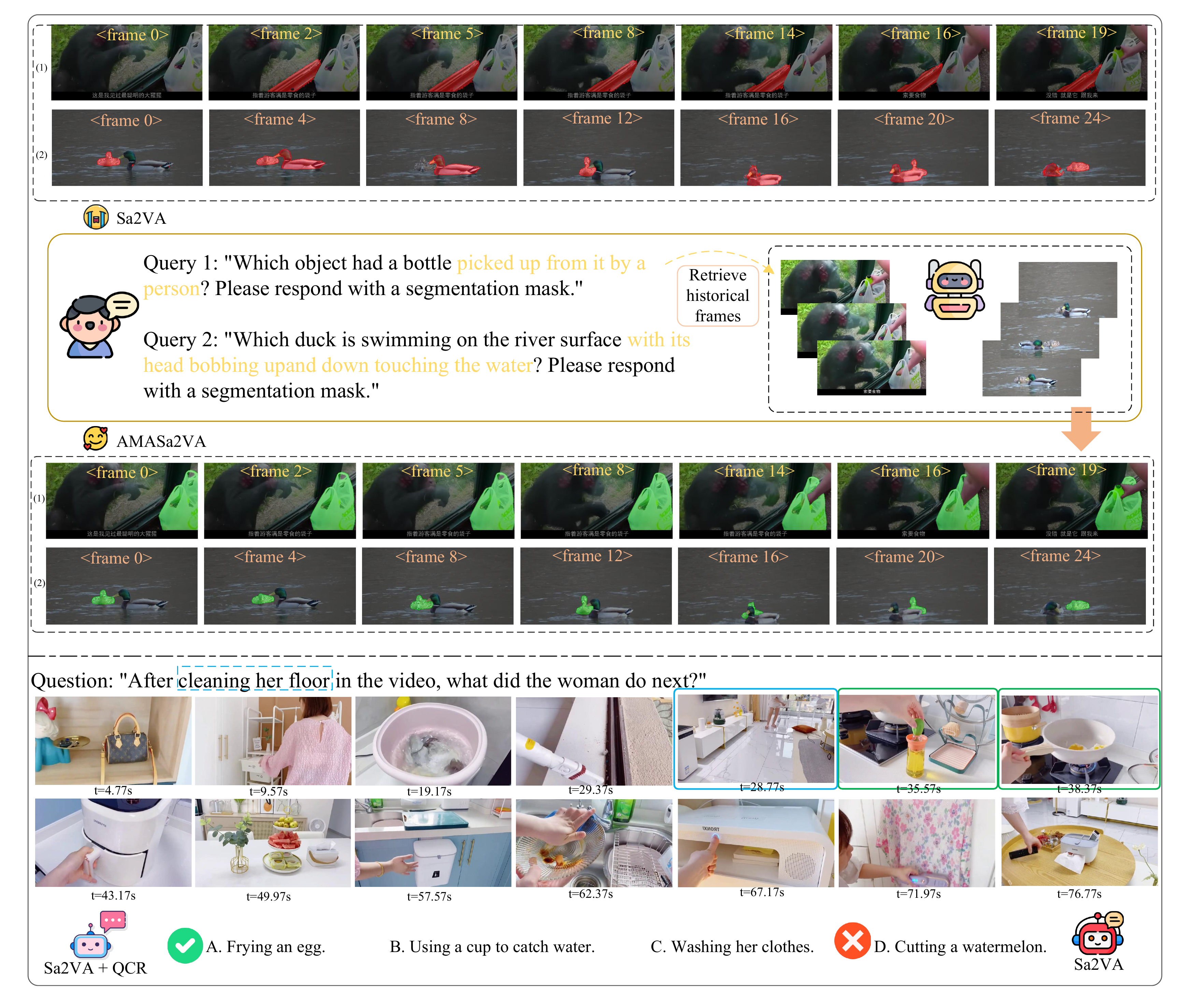}
\caption{Qualitative analysis of query-conditioned temporal evidence utilization.}
\label{fig_qualitative}
\end{figure*}
Figure~\ref{fig_qualitative} visualizes the historical observations retrieved by the proposed memory module together with the corresponding segmentation results. In the bottle-interaction and duck-motion examples, the retrieved frames capture query-relevant interaction and motion cues that provide complementary evidence for cross-temporal target identification. Compared with the original Sa2VA predictions, AMaSa2VA achieves more consistent target localization and segmentation across the sampled frames, demonstrating the effectiveness of the proposed object-centric memory and sparse retrieval mechanism in exploiting relevant historical context.For the Video-MME question-answering examples, green boxes denote frames highly relevant to the given question, whereas blue boxes indicate moderately relevant frames, illustrating the question-conditioned prioritization of task-relevant temporal evidence.
\begin{table}[t]
\centering
\caption{Component-wise ablation study on ReVOS~\cite{yan2024visa} 
and MeViS (\texttt{val\_u})~\cite{ding2023mevis}.}
\label{tab:component_ablation}
\footnotesize
\setlength{\tabcolsep}{4.2pt}
\renewcommand{\arraystretch}{1.08}
\resizebox{\columnwidth}{!}{%
\begin{tabular}{l|ccc|ccc}
\toprule
\multirow{2}{*}{\textbf{Method}}
& \multicolumn{3}{c|}{\textbf{ReVOS}~\cite{yan2024visa}}
& \multicolumn{3}{c}{\textbf{MeViS (\texttt{val\_u})}~\cite{ding2023mevis}} \\
& $\mathcal{J}$ & $\mathcal{F}$ & $\mathcal{J}\&\mathcal{F}$
& $\mathcal{J}$ & $\mathcal{F}$ & $\mathcal{J}\&\mathcal{F}$ \\
\midrule

Sa2VA-1B~\cite{yuan2025sa2va}
& 44.90 & 50.30 & 47.60
& 49.00 & 57.50 & 53.20 \\

Ours (w/o object-centric representation)
& {49.68}
& {54.97}
&  {52.33}
&  {49.30}
&  {57.89}
&  {53.59} \\

Ours (w/o sparse retrieval)
&  {49.54}
&  {54.83}
&  {52.19}
&  {49.17}
&  {57.84}
&  {53.50} \\

Ours (w/o memory compression)
&  {49.65}
&  {54.95}
&  {52.30}
&  {49.36}
&  {57.95}
&  {53.65} \\

Ours (w/o adapter training)
& 49.70 & 55.00 & 52.40
& 49.60 & 57.50 & 53.60 \\

Ours (w/o adaptive gating)
&  {43.70}
&  {49.52}
&  {46.61}
&  {45.67}
&  {54.47}
&  {50.07} \\

Ours (w/o fallback routing)
& 50.60 & 56.20 & 53.40
& 50.20 & 57.60 & 53.90 \\

  Ours (shuffled memory)
&   46.00
&   51.20
&   48.60
&   47.20
&   56.20
&   51.70 \\

\textbf{\emph{AMaSa2VA-1B (Ours)}}
& \boldmath$51.70$
& \boldmath$57.40$
& \boldmath$54.60$
& \boldmath$50.40$
& \boldmath$58.90$
& \boldmath$54.60$ \\

\bottomrule
\end{tabular}%
}
\end{table}

\begin{table}[t]
\centering
\caption{Comparison of different memory compression strategies.}
\label{tab:memory_compression}
\footnotesize
\setlength{\tabcolsep}{4.8pt}
\renewcommand{\arraystretch}{1.08}
\resizebox{\columnwidth}{!}{%
\begin{tabular}{lccc}
\toprule
\textbf{Compression Strategy}
& \textbf{Capacity}
& \textbf{ReVOS}~\cite{yan2024visa}
& \textbf{MeViS (\texttt{val\_u})}~\cite{ding2023mevis} \\
&
& $\mathcal{J}\&\mathcal{F}$
& $\mathcal{J}\&\mathcal{F}$ \\
\midrule

Temporal average pooling
& 8
& 52.29
& 53.61 \\

FIFO
& 8
& 52.44
& 53.64 \\

No compression
& All
& 52.30
& 53.65 \\

Similarity-based merging
& 8
& \textbf{53.40}
& \textbf{53.90} \\

\bottomrule
\end{tabular}
}
\end{table}
\begin{figure*}[!b]
\centering
\includegraphics[width=6in]{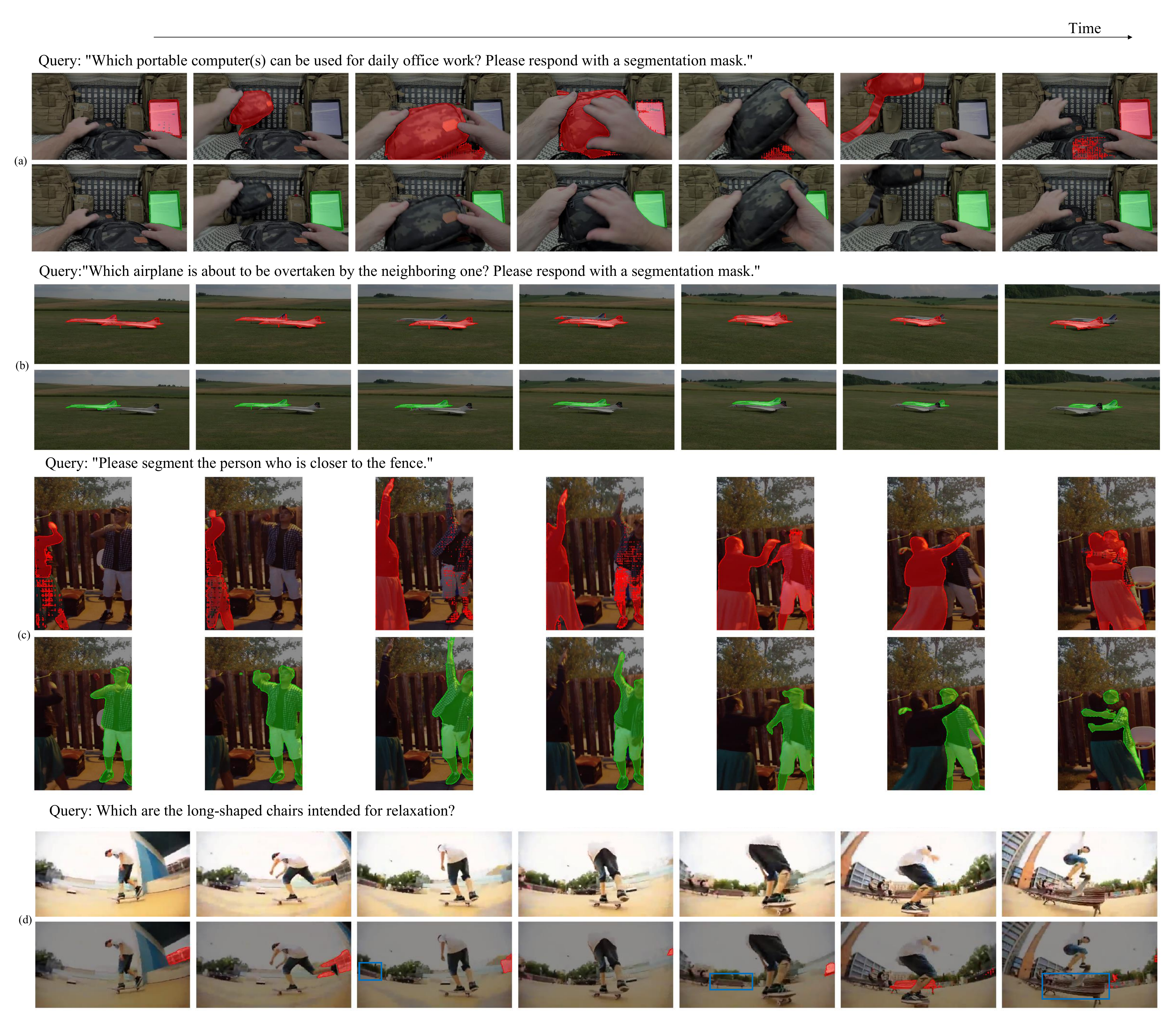}%
\caption{Qualitative comparison with Sa2VA on ReVOS and failure case analysis.In (a)-(c), the upper rows show the results of Sa2VA, while the lower rows show the corresponding results of our AMaSa2VA on the ReVOS dataset. (d) presents a representative failure case of our method.
}
\label{fig_second_case}
\end{figure*}
\subsection{Ablation Studies}

Table~\ref{tab:component_ablation} reports the component-wise ablation results on
ReVOS~\cite{yan2024visa} and MeViS (\texttt{val\_u})~\cite{ding2023mevis}.
To avoid confounding the effect of fallback routing with the preceding memory
modules, we use the core memory branch without routing as the common reference
for the component-wise variants. On ReVOS, replacing object-centric pooling
with global pooling and replacing Top-$K$ retrieval with dense aggregation over
all memory entries reduce $\mathcal{J}\&\mathcal{F}$ from 53.40 to 52.33 and
52.19, respectively, showing that target-specific memory representation and
selective retrieval are particularly useful in reasoning-intensive scenarios.
Removing adapter training also decreases the score to 52.40.Replacing adaptive gating with fixed fusion substantially degrades performance, yielding 46.61 on ReVOS and 50.07 on MeViS, indicating that unconditional memory injection can introduce substantial negative transfer.
Finally,compatibility-aware fallback routing further improves the core branch from 53.40/53.90 to 54.60/54.60 on ReVOS/MeViS.
Furthermore, we randomly shuffle memory values within each referring expression while keeping retrieval, gating, and routing unchanged. As shown in Table III, shuffled memory reduces J\&F to 48.60 on ReVOS and 51.70 on MeViS val\_u, remaining above the Sa2VA baseline on ReVOS (47.60) but below it on MeViS (53.20). This difference suggests dataset-dependent sensitivity to mismatched memory, highlighting that similarity-based routing cannot fully prevent negative transfer.
We further analyze the behavior of the compatibility-aware routing mechanism.
With $c_0=0.80$, $c_1=0.95$, and $\tau_{\mathrm{route}}=0.6167$,
the routing threshold corresponds to a cosine similarity of approximately
0.893 between the adapted prompt and the original prompt. The
memory-augmented branch is activated for 53.2\% and 41.5\% of frame-level
routing decisions on ReVOS and MeViS (\texttt{val\_u}), respectively.
The corresponding $g_{\mathrm{cos}}$ values have means of 0.67 and 0.61,
with standard deviations of 0.22 and 0.23, respectively. These results
show that the memory branch is selectively activated rather than
universally applied.

Table~\ref{tab:memory_compression} further compares different memory management strategies, where the bounded variants use a capacity of eight entries and the uncompressed reference retains all historical entries. Similarity-based merging achieves 53.40 and 53.90 $\mathcal{J}\&\mathcal{F}$ on ReVOS and MeViS, outperforming FIFO, temporal averaging, and uncompressed memory. These results suggest that similarity-based compression can remove temporally redundant observations while retaining informative historical evidence under a bounded memory budget.

\begin{figure}[!t]
\centering
\includegraphics[width=3.5in]{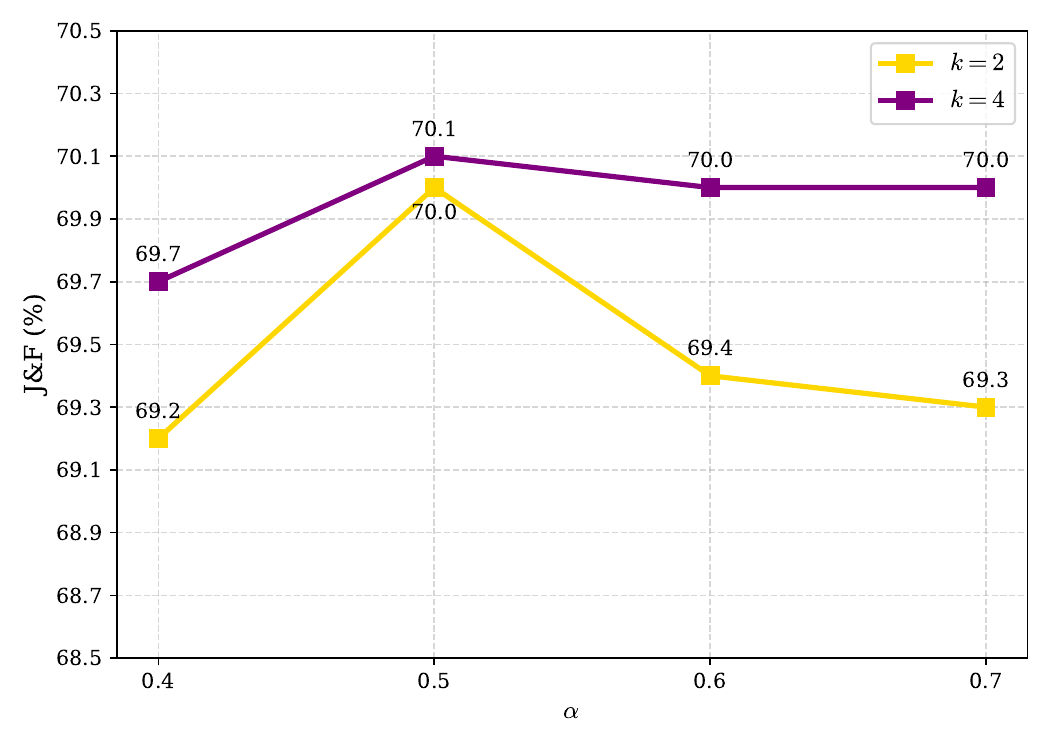}%
\caption{Ablation study on the fusion coefficient $\alpha$ and the Top-$K$ retrieval size $K$.}
\label{fig_xiaorong}
\end{figure}

Figure~\ref{fig_xiaorong} analyzes the fusion coefficient $\alpha$ and the Top-$K$ retrieval size $K$ on Ref-DAVIS17~\cite{khoreva2018refdavis}. Increasing $K$ from 2 to 4 consistently improves performance across the tested $\alpha$ values, with gains of 0.5, 0.1, 0.6, and 0.7 $\mathcal{J}\&\mathcal{F}$ points at $\alpha=0.4$, $0.5$, $0.6$, and $0.7$, respectively. The best result of 70.1 is obtained at $\alpha=0.5$ and $K=4$. Overall, the results show that a moderate fusion strength together with a broader but still sparse retrieval range provides the most effective use of historical evidence.

\subsection{Efficiency Analysis}
We further evaluate the accuracy--efficiency trade-off of AMaSa2VA using Sa2VA-1B on MeViS \texttt{val\_u}. Both methods are evaluated on the same 793 referring expressions under identical hardware and inference settings. As shown in Table~\ref{tab:efficiency}, AMaSa2VA improves $\mathcal{J}\&\mathcal{F}$ from 53.2 to 54.6, while increasing the inference time from 7.88 to 9.55 s per sample. Peak GPU memory increases only slightly from 24,686 to 24,824 MiB, since the bounded memory bank stores only a small number of compact 256-dimensional historical representations rather than dense frame-level features. The additional latency mainly arises from historical evidence retrieval, prompt adaptation, adaptive fusion, and memory updating during sequential inference. The lightweight prompt adapter introduces only 0.79M additional trainable parameters, while the remaining memory and routing operations require no additional learnable parameters. Overall, AMaSa2VA provides improved segmentation accuracy with moderate inference-time overhead and limited additional GPU memory consumption.
\begin{table}[t]
\centering
\caption{ {Accuracy--efficiency comparison on MeViS \texttt{val\_u} using Sa2VA-1B.}}
\label{tab:efficiency}
\scriptsize
\setlength{\tabcolsep}{4pt}
\renewcommand{\arraystretch}{1.08}

\begin{tabular}{lccc}
\toprule
\textbf{Method} &
\textbf{$\mathcal{J}\&\mathcal{F}$} &
\shortstack{\textbf{Inference Time}\\\textbf{(s/sample)}} &
\shortstack{\textbf{Peak Memory}\\\textbf{(MiB)}} \\
\midrule
Sa2VA-1B
& 53.2
& 7.88
& 24,686 \\

AMaSa2VA-1B
& 54.6
& 9.55
& 24,824 \\
\bottomrule
\end{tabular}
\end{table}
\subsection{Visualization}

Figure~\ref{fig_second_case} presents qualitative comparisons between Sa2VA and AMaSa2VA on ReVOS. In (a)--(c), AMaSa2VA provides more stable target localization and segmentation under partial occlusion and foreground interference, similar-instance ambiguity, and spatial-relation-guided referring expressions, demonstrating the benefit of complementary historical evidence for cross-temporal target identification. Figure~\ref{fig_second_case}(d) shows a representative failure case, where rapid motion, strong perspective variation, and similarly shaped distractors jointly weaken historical-to-current correspondence and lead to incorrect localization. These results highlight both the effectiveness and the current limitation of the proposed historical evidence retrieval mechanism.
\section{Conclusion}
In this paper, we address a key limitation of existing MLLM-based video
segmentation methods, namely the lack of an explicit mechanism for exploiting
task-relevant historical visual evidence under complex temporal dynamics.
To this end, we propose AMaSa2VA, a memory augmentation framework that combines
non-parametric task-conditioned retrieval and learnable prompt adaptation with
compatibility-aware fallback for risk control.

The framework further extends the principle of query-conditioned temporal
evidence utilization from object-centric memory retrieval to adaptive visual
evidence allocation for video understanding. Experiments on video segmentation
and understanding benchmarks demonstrate consistent improvements over the
corresponding Sa2VA baselines with modest additional overhead. Nevertheless,
the current framework remains limited by sparse long-range evidence coverage
and the quality of mask-conditioned historical representations. Future work
will explore more adaptive memory management and long-range temporal modeling
for more robust video segmentation and understanding.
\vspace{11pt}
\bibliographystyle{IEEEtran}
\bibliography{ref}  

@article{yin2024mllm_survey,
  title   = {A Survey on Multimodal Large Language Models},
  author  = {Yin, Shukang and Fu, Chaoyou and Zhao, Sirui and Li, Ke and Sun, Xing and Xu, Tong and Chen, Enhong},
  journal = {National Science Review},
  volume  = {11},
  number  = {12},
  pages   = {nwae403},
  year    = {2024},
  doi     = {10.1093/nsr/nwae403}
}

@inproceedings{li2022blip,
  title     = {{BLIP}: Bootstrapping Language-Image Pre-training for Unified Vision-Language Understanding and Generation},
  author    = {Li, Junnan and Li, Dongxu and Xiong, Caiming and Hoi, Steven C. H.},
  booktitle = {Proceedings of the 39th International Conference on Machine Learning (ICML)},
  pages     = {12888--12900},
  year      = {2022}
}

@inproceedings{li2023blip2,
  title     = {{BLIP}-2: Bootstrapping Language-Image Pre-training with Frozen Image Encoders and Large Language Models},
  author    = {Li, Junnan and Li, Dongxu and Savarese, Silvio and Hoi, Steven C. H.},
  booktitle = {Proceedings of the 40th International Conference on Machine Learning (ICML)},
  pages     = {19730--19742},
  year      = {2023}
}

@inproceedings{liu2023visual_instruction_tuning,
  title     = {Visual Instruction Tuning},
  author    = {Liu, Haotian and Li, Chunyuan and Wu, Qingyang and Lee, Yong Jae},
  booktitle = {Advances in Neural Information Processing Systems (NeurIPS)},
  year      = {2023}
}

@inproceedings{liu2024llava15,
  title     = {Improved Baselines with Visual Instruction Tuning},
  author    = {Liu, Haotian and Li, Chunyuan and Li, Yuheng and Lee, Yong Jae},
  booktitle = {Proceedings of the IEEE/CVF Conference on Computer Vision and Pattern Recognition (CVPR)},
  year      = {2024}
}

@inproceedings{zhang2023videollama,
  title     = {Video-{LLaMA}: An Instruction-tuned Audio-Visual Language Model for Video Understanding},
  author    = {Zhang, Hang and Li, Xin and Bing, Lidong},
  booktitle = {Proceedings of the 2023 Conference on Empirical Methods in Natural Language Processing: System Demonstrations (EMNLP Demos)},
  pages     = {543--553},
  year      = {2023}
}

@inproceedings{lin2024videollava,
  title     = {Video-{LLaVA}: Learning United Visual Representation by Alignment Before Projection},
  author    = {Lin, Bin and Ye, Yang and Zhu, Bin and Cui, Jiaxi and Ning, Munan and Jin, Peng and Yuan, Li},
  booktitle = {Proceedings of the 2024 Conference on Empirical Methods in Natural Language Processing (EMNLP)},
  year      = {2024}
}

@inproceedings{li2024llamavid,
  title     = {{LLaMA}-{VID}: An Image is Worth 2 Tokens in Large Language Models},
  author    = {Li, Yanwei and Wang, Chengyao and Jia, Jiaya},
  booktitle = {European Conference on Computer Vision (ECCV)},
  year      = {2024}
}

@inproceedings{liu2024stllm,
  title     = {{ST-LLM}: Large Language Models Are Effective Temporal Learners},
  author    = {Liu, Ruyang and Li, Chen and Tang, Haoran and Ge, Yixiao and Shan, Ying and Li, Ge},
  booktitle = {European Conference on Computer Vision (ECCV)},
  year      = {2024}
}

@inproceedings{maaz2024videochatgpt,
  title     = {Video-{ChatGPT}: Towards Detailed Video Understanding via Large Vision and Language Models},
  author    = {Maaz, Muhammad and Rasheed, Hanoona Abdul and Khan, Salman and Khan, Fahad Shahbaz},
  booktitle = {Proceedings of the 62nd Annual Meeting of the Association for Computational Linguistics (ACL)},
  year      = {2024}
}

@inproceedings{kirillov2023segment,
  title     = {Segment Anything},
  author    = {Kirillov, Alexander and Mintun, Eric and Ravi, Nikhila and Mao, Hanzi and Rolland, Chlo{\'e} and Gustafson, Laura and Xiao, Tete and Whitehead, Spencer and Berg, Alexander C. and Lo, Wan-Yen and Doll{\'a}r, Piotr and Girshick, Ross},
  booktitle = {Proceedings of the IEEE/CVF International Conference on Computer Vision (ICCV)},
  pages     = {4015--4026},
  year      = {2023}
}

@inproceedings{ravi2025sam2,
  title     = {{SAM} 2: Segment Anything in Images and Videos},
  author    = {Ravi, Nikhila and Gabeur, Valentin and Hu, Yuan-Ting and Hu, Ronghang and Ryali, Chaitanya and Ma, Tengyu and Khedr, Haitham and R{\"a}dle, Roman and Rolland, Chlo{\'e} and Gustafson, Laura and others},
  booktitle = {International Conference on Learning Representations (ICLR)},
  year      = {2025}
}

@inproceedings{yuan2024osprey,
  title     = {Osprey: Pixel Understanding with Visual Instruction Tuning},
  author    = {Yuan, Yuqian and Li, Wentong and Liu, Jian and Tang, Dongqi and Luo, Xinjie and Qin, Chi and Zhang, Lei and Zhu, Jianke},
  booktitle = {Proceedings of the IEEE/CVF Conference on Computer Vision and Pattern Recognition (CVPR)},
  year      = {2024}
}

@inproceedings{lai2024lisa,
  title     = {{LISA}: Reasoning Segmentation via Large Language Model},
  author    = {Lai, Xin and Tian, Zhuotao and Chen, Yukang and Li, Yanwei and Yuan, Yuhui and Liu, Shu and Jia, Jiaya},
  booktitle = {Proceedings of the IEEE/CVF Conference on Computer Vision and Pattern Recognition (CVPR)},
  pages     = {9579--9589},
  year      = {2024}
}

@inproceedings{rasheed2024glamm,
  title     = {{GLaMM}: Pixel Grounding Large Multimodal Model},
  author    = {Rasheed, Hanoona and Maaz, Muhammad and Shaji, Sahal and Shaker, Abdelrahman and Khan, Salman and Cholakkal, Hisham and Anwer, Rao M. and Xing, Eric and Yang, Ming-Hsuan and Khan, Fahad S.},
  booktitle = {Proceedings of the IEEE/CVF Conference on Computer Vision and Pattern Recognition (CVPR)},
  pages     = {13009--13018},
  year      = {2024}
}

@inproceedings{ren2024pixellm,
  title     = {{PixelLM}: Pixel Reasoning with Large Multimodal Model},
  author    = {Ren, Zhongwei and Huang, Zhicheng and Wei, Yunchao and Zhao, Yao and Fu, Dongmei and Feng, Jiashi and Jin, Xiaojie},
  booktitle = {Proceedings of the IEEE/CVF Conference on Computer Vision and Pattern Recognition (CVPR)},
  pages     = {26374--26383},
  year      = {2024}
}

@inproceedings{xia2024gsva,
  title     = {{GSVA}: Generalized Segmentation via Multimodal Large Language Models},
  author    = {Xia, Zhuofan and Han, Dongchen and Han, Yizeng and Pan, Xuran and Song, Shiji and Huang, Gao},
  booktitle = {Proceedings of the IEEE/CVF Conference on Computer Vision and Pattern Recognition (CVPR)},
  pages     = {3858--3869},
  year      = {2024}
}

@inproceedings{zhang2024omgllava,
  title     = {{OMG}-{LLaVA}: Bridging Image-level, Object-level, Pixel-level Reasoning and Understanding},
  author    = {Zhang, Tao and Li, Xiangtai and Fei, Hao and Yuan, Haobo and Wu, Shengqiong and Ji, Shunping and Loy, Chen Change and Yan, Shuicheng},
  booktitle = {Advances in Neural Information Processing Systems (NeurIPS)},
  year      = {2024}
}

@inproceedings{zhang2024psalm,
  title     = {{PSALM}: Pixelwise Segmentation with Large Multi-Modal Model},
  author    = {Zhang, Zheng and Ma, Yeyao and Zhang, Enming and Bai, Xiang},
  booktitle = {European Conference on Computer Vision (ECCV)},
  year      = {2024}
}

@inproceedings{cai2024vipllava,
  title     = {{ViP}-{LLaVA}: Making Large Multimodal Models Understand Arbitrary Visual Prompts},
  author    = {Cai, Mu and Liu, Haotian and Mustikovela, Siva Karthik and Meyer, Gregory P. and Chai, Yuning and Park, Dennis and Lee, Yong Jae},
  booktitle = {Proceedings of the IEEE/CVF Conference on Computer Vision and Pattern Recognition (CVPR)},
  year      = {2024}
}

@inproceedings{zhang2024groundhog,
  title     = {{GROUNDHOG}: Grounding Large Language Models to Holistic Segmentation},
  author    = {Zhang, Yichi and Ma, Ziqiao and Gao, Xiaofeng and Shakiah, Suhaila and Gao, Qiaozi and Chai, Joyce},
  booktitle = {Proceedings of the IEEE/CVF Conference on Computer Vision and Pattern Recognition (CVPR)},
  year      = {2024}
}

@inproceedings{zhang2024llava_grounding,
  title     = {{LLaVA}-Grounding: Grounded Visual Chat with Large Multimodal Models},
  author    = {Zhang, Hao and Li, Hongyang and Li, Feng and Ren, Tianhe and Zou, Xueyan and Liu, Shilong and Huang, Shijia and Gao, Jianfeng and Li, Chunyuan and Yang, Jianwei and others},
  booktitle = {European Conference on Computer Vision (ECCV)},
  year      = {2024}
}

@article{zhou2023video_segmentation_survey,
  title   = {A Survey on Deep Learning Technique for Video Segmentation},
  author  = {Zhou, Tianfei and Porikli, Fatih and Crandall, David J. and Van Gool, Luc and Wang, Wenguan},
  journal = {IEEE Transactions on Pattern Analysis and Machine Intelligence},
  volume  = {45},
  number  = {6},
  pages   = {7099--7122},
  year    = {2023}
}

@inproceedings{oh2019stm,
  title     = {Video Object Segmentation Using Space-Time Memory Networks},
  author    = {Oh, Seoung Wug and Lee, Joon-Young and Xu, Ning and Kim, Seon Joo},
  booktitle = {Proceedings of the IEEE/CVF International Conference on Computer Vision (ICCV)},
  year      = {2019}
}

@inproceedings{yang2021aot,
  title     = {Associating Objects with Transformers for Video Object Segmentation},
  author    = {Yang, Zongxin and Wei, Yunchao and Yang, Yi},
  booktitle = {Advances in Neural Information Processing Systems (NeurIPS)},
  year      = {2021}
}

@inproceedings{yang2022deaot,
  title     = {{DeAOT}: Decoupling Features in Hierarchical Propagation for Video Object Segmentation},
  author    = {Yang, Zongxin and Yang, Yi},
  booktitle = {Advances in Neural Information Processing Systems (NeurIPS)},
  year      = {2022}
}

@inproceedings{cheng2022xmem,
  title     = {{XMem}: Long-Term Video Object Segmentation with an Atkinson-Shiffrin Memory Model},
  author    = {Cheng, Ho Kei and Schwing, Alexander G.},
  booktitle = {European Conference on Computer Vision (ECCV)},
  year      = {2022}
}

@inproceedings{cheng2024cutie,
  title     = {Putting the Object Back into Video Object Segmentation},
  author    = {Cheng, Ho Kei and Oh, Seoung Wug and Price, Brian and Lee, Joon-Young and Schwing, Alexander G.},
  booktitle = {Proceedings of the IEEE/CVF Conference on Computer Vision and Pattern Recognition (CVPR)},
  year      = {2024}
}

@inproceedings{li2024univs,
  title     = {{UniVS}: Unified and Universal Video Segmentation with Prompts as Queries},
  author    = {Li, Minghan and Li, Shuai and Zhang, Xindong and Zhang, Lei},
  booktitle = {Proceedings of the IEEE/CVF Conference on Computer Vision and Pattern Recognition (CVPR)},
  year      = {2024}
}

@inproceedings{li2023tubelink,
  title     = {Tube-Link: A Flexible Cross Tube Baseline for Universal Video Segmentation},
  author    = {Li, Xiangtai and Yuan, Haobo and Zhang, Wenwei and Cheng, Guangliang and Pang, Jiangmiao and Loy, Chen Change},
  booktitle = {Proceedings of the IEEE/CVF International Conference on Computer Vision (ICCV)},
  year      = {2023}
}

@inproceedings{zhang2023dvis,
  title     = {{DVIS}: Decoupled Video Instance Segmentation Framework},
  author    = {Zhang, Tao and Tian, Xingye and Wu, Yu and Ji, Shunping and Wang, Xuebo and Zhang, Yuan and Wan, Pengfei},
  booktitle = {Proceedings of the IEEE/CVF International Conference on Computer Vision (ICCV)},
  year      = {2023}
}

@article{zhang2025dvispp,
  title   = {{DVIS}++: Improved Decoupled Framework for Universal Video Segmentation},
  author  = {Zhang, Tao and Tian, Xingye and Zhou, Yikang and Ji, Shunping and Wang, Xuebo and Tao, Xin and Zhang, Yuan and Wan, Pengfei and Wang, Zhongyuan and Wu, Yu},
  journal = {IEEE Transactions on Pattern Analysis and Machine Intelligence},
  year    = {2025}
}

@inproceedings{botach2022mttr,
  title     = {End-to-End Referring Video Object Segmentation with Multimodal Transformers},
  author    = {Botach, Adam and Zheltonozhskii, Evgenii and Baskin, Chaim},
  booktitle = {Proceedings of the IEEE/CVF Conference on Computer Vision and Pattern Recognition (CVPR)},
  year      = {2022}
}

@inproceedings{wu2022referformer,
  title     = {Language as Queries for Referring Video Object Segmentation},
  author    = {Wu, Jiannan and Jiang, Yi and Sun, Peize and Yuan, Zehuan and Luo, Ping},
  booktitle = {Proceedings of the IEEE/CVF Conference on Computer Vision and Pattern Recognition (CVPR)},
  year      = {2022}
}

@inproceedings{wu2023unirefpp,
  title     = {{UniRef}++: Segment Every Reference Object in Spatial and Temporal Spaces},
  author    = {Wu, Jiannan and Jiang, Yi and Yan, Bin and Lu, Huchuan and Yuan, Zehuan and Luo, Ping},
  booktitle = {Proceedings of the IEEE/CVF International Conference on Computer Vision (ICCV)},
  year      = {2023}
}

@inproceedings{wu2023onlinerefer,
  title     = {OnlineRefer: A Simple Online Baseline for Referring Video Object Segmentation},
  author    = {Wu, Dongming and Wang, Tiancai and Zhang, Yuang and Zhang, Xiangyu and Shen, Jianbing},
  booktitle = {Proceedings of the IEEE/CVF International Conference on Computer Vision (ICCV)},
  pages     = {2761--2770},
  year      = {2023}
}

@inproceedings{ding2023mevis,
  title     = {{MeViS}: A Large-scale Benchmark for Video Segmentation with Motion Expressions},
  author    = {Ding, Henghui and Liu, Chang and He, Shuting and Jiang, Xudong and Loy, Chen Change},
  booktitle = {Proceedings of the IEEE/CVF International Conference on Computer Vision (ICCV)},
  year      = {2023}
}

@inproceedings{yan2024visa,
  title     = {{VISA}: Reasoning Video Object Segmentation via Large Language Models},
  author    = {Yan, Cilin and Wang, Haochen and Yan, Shilin and Jiang, Xiaolong and Hu, Yao and Kang, Guoliang and Xie, Weidi and Gavves, Efstratios},
  booktitle = {European Conference on Computer Vision (ECCV)},
  year      = {2024}
}

@inproceedings{bai2024videolisa,
  title     = {One Token to Seg Them All: Language Instructed Reasoning Segmentation in Videos},
  author    = {Bai, Zechen and He, Tong and Mei, Haiyang and Wang, Pichao and Gao, Ziteng and Chen, Joya and Liu, Lei and Zhang, Zheng and Shou, Mike Zheng},
  booktitle = {Advances in Neural Information Processing Systems (NeurIPS)},
  year      = {2024}
}

@inproceedings{wei2025instructseg,
  title     = {InstructSeg: Unifying Instructed Visual Segmentation with Multi-modal Large Language Models},
  author    = {Wei, Cong and Zhong, Yujie and Tan, Haoxian and Zeng, Yingsen and Liu, Yong and Wang, Hongfa and Yang, Yujiu},
  booktitle = {Proceedings of the IEEE/CVF International Conference on Computer Vision (ICCV)},
  year      = {2025}
}

@article{hinton2015distilling,
  title   = {Distilling the Knowledge in a Neural Network},
  author  = {Hinton, Geoffrey and Vinyals, Oriol and Dean, Jeff},
  journal = {arXiv preprint arXiv:1503.02531},
  year    = {2015}
}

@article{yuan2025sa2va,
  title   = {{Sa2VA}: Marrying {SAM}2 with {LLaVA} for Dense Grounded Understanding of Images and Videos},
  author  = {Yuan, Haobo and Li, Xiangtai and Zhang, Tao and Huang, Zilong and Xu, Shilin and Ji, Shunping and Tong, Yunhai and Qi, Lu and Feng, Jiashi and Yang, Ming-Hsuan},
  journal = {arXiv preprint arXiv:2501.04001},
  year    = {2025}
}

@inproceedings{khoreva2018refdavis,
  author    = {Anna Khoreva and Anna Rohrbach and Bernt Schiele},
  title     = {Video Object Segmentation with Referring Expressions},
  booktitle = {Proceedings of the European Conference on Computer Vision (ECCV) Workshops},
  month     = {September},
  year      = {2018}
}

@inproceedings{fu2025videomme,
  author    = {Chaoyou Fu and Yuhan Dai and Yongdong Luo and Lei Li and Shuhuai Ren and Renrui Zhang and Zihan Wang and Chenyu Zhou and Yunhang Shen and Mengdan Zhang and Peixian Chen and Yanwei Li and Shaohui Lin and Sirui Zhao and Ke Li and Tong Xu and Xiawu Zheng and Enhong Chen and Rongrong Ji and Xing Sun},
  title     = {Video-MME: The First-Ever Comprehensive Evaluation Benchmark of Multi-modal LLMs in Video Analysis},
  booktitle = {Proceedings of the IEEE/CVF Conference on Computer Vision and Pattern Recognition (CVPR)},
  pages     = {24108--24118},
  year      = {2025}
}

@article{zhu2023trackgpt,
  author  = {Jiawen Zhu and Zhi{-}Qi Cheng and Jun{-}Yan He and Chenyang Li and Bin Luo and Huchuan Lu and Yifeng Geng and Xuansong Xie},
  title   = {Tracking with Human-Intent Reasoning},
  journal = {arXiv preprint arXiv:2312.17448},
  year    = {2023}
}

@inproceedings{wang2025rga3,
  title={Object-centric Video Question Answering with Visual Grounding and Referring},
  author={Wang, Haochen and Chen, Qirui and Yan, Cilin and Cai, Jiayin and Jiang, Xiaolong and Hu, Yao and Xie, Weidi and Gavves, Stratis},
  booktitle={Proceedings of the IEEE/CVF International Conference on Computer Vision},
  pages={22274--22284},
  year={2025}
}

@article{dang2026desa2va,
  author={Jisheng Dang and Xudong Wu and Haowen Yan and Huicheng Zheng and Wei-Shi Zheng and Jianhuang Lai and Bin Hu and Tat-Seng Chua},
  title={Decoupled Seg Tokens Make Stronger Reasoning Video Segmenter and Grounder},
  journal={IEEE Transactions on Pattern Analysis and Machine Intelligence},
  year={2026},
  pages={1--17},
  doi={10.1109/TPAMI.2026.3696843},
  note={Early Access}
}

@article{dang2026sstp,
  author={Jisheng Dang and Huicheng Zheng and Zhixuan Chen and Zhang Li and Yulan Guo and Tat-Seng Chua},
  title={Fast Track Anything With Sparse Spatio-Temporal Propagation for Unified Video Segmentation},
  journal={IEEE Transactions on Image Processing},
  volume={35},
  pages={955--969},
  year={2026}
}

@article{dang2026vdn,
  author={Jisheng Dang and Huicheng Zheng and Yulan Guo and Jianhuang Lai and Bin Hu and Tat-Seng Chua},
  title={Video Decoupling Networks for Accurate, Efficient, Generalizable, and Robust Video Object Segmentation},
  journal={IEEE Transactions on Image Processing},
  volume={35},
  pages={1218--1230},
  year={2026}
}

@article{dang2024stcm,
  author={Jisheng Dang and Huicheng Zheng and Xiaohao Xu and Longguang Wang and Yulan Guo},
  title={Beyond Appearance: Multi-Frame Spatio-Temporal Context Memory Networks for Efficient and Robust Video Object Segmentation},
  journal={IEEE Transactions on Image Processing},
  volume={33},
  pages={4853--4866},
  year={2024}
}

@article{dang2023imsfr,
  author={Jisheng Dang and Huicheng Zheng and Jinming Lai and Xu Yan and Yulan Guo},
  title={Efficient and Robust Video Object Segmentation Through Isogenous Memory Sampling and Frame Relation Mining},
  journal={IEEE Transactions on Image Processing},
  volume={32},
  pages={3924--3938},
  year={2023}
}

@article{dang2025asm,
  author={Jisheng Dang and Huicheng Zheng and Xiaohao Xu and Longguang Wang and Qingyong Hu and Yulan Guo},
  title={Adaptive Sparse Memory Networks for Efficient and Robust Video Object Segmentation},
  journal={IEEE Transactions on Neural Networks and Learning Systems},
  volume={36},
  number={2},
  pages={3820--3833},
  year={2025}
}

@article{dang2026synpo,
  author={Jisheng Dang and Yizhou Zhang and Hao Ye and Teng Wang and Yulan Guo and Bin Hu},
  title={{SynPO}: Synergizing Descriptiveness and Preference Optimization for Video Detailed Captioning},
  journal={IEEE Transactions on Image Processing},
  volume={35},
  pages={3780--3792},
  year={2026}
}

@article{dang2024tspsm,
  author={Jisheng Dang and Huicheng Zheng and Bimei Wang and Longguang Wang and Yulan Guo},
  title={Temporo-Spatial Parallel Sparse Memory Networks for Efficient Video Object Segmentation},
  journal={IEEE Transactions on Intelligent Transportation Systems},
  volume={25},
  number={11},
  pages={17291--17304},
  year={2024}
}

\vfill

\end{document}